\documentclass[11pt]{article}
\usepackage[letterpaper,textwidth=6.18in,textheight=9.0in,centering]{geometry}
\usepackage[T1]{fontenc}
\usepackage{lmodern}
\usepackage{amsmath,amssymb,amsthm,mathtools}
\usepackage{microtype}
\usepackage{enumitem}
\usepackage[round,authoryear]{natbib}
\usepackage{algorithm,algorithmic}
\usepackage{booktabs,array,tabularx}
\usepackage{xcolor}
\usepackage{tikz}
\usetikzlibrary{arrows.meta,calc}
\usepackage{placeins}

\definecolor{link}{RGB}{18,58,100}
\usepackage[colorlinks=true,allcolors=link,bookmarksnumbered=true]{hyperref}
\hypersetup{pdftitle={First-Order Convergence to Local Minimax Points},pdfauthor={Yixuan Chen, Kangning Cui, Jeonseong Kim, Wei Tang},pdfcreator={},pdfproducer={}}
\ifdefined\pdfinfoomitdate\pdfinfoomitdate=1\fi
\ifdefined\pdftrailerid\pdftrailerid{}\fi
\ifdefined\pdfsuppressptexinfo\pdfsuppressptexinfo=15\fi
\allowdisplaybreaks[1]
\setlist[enumerate]{label=\textup{(\roman*)},leftmargin=2em,itemsep=2pt,topsep=4pt}
\newtheorem{theorem}{Theorem}
\newtheorem{corollary}[theorem]{Corollary}
\newtheorem{lemma}[theorem]{Lemma}
\newtheorem{proposition}[theorem]{Proposition}
\theoremstyle{definition}
\newtheorem{definition}{Definition}
\newcommand{\R}{\mathbb R}
\newcommand{\N}{\mathbb N}
\newcommand{\norm}[1]{\lVert #1\rVert}
\newcommand{\supn}[1]{\lVert #1\rVert_\infty}
\newcommand{\tr}{^{\mathsf T}}
\newcommand{\LMM}{\operatorname{LMM}}
\newcommand{\Stat}{\operatorname{Stat}}
\newcommand{\diam}{\operatorname{diam}}
\newcommand{\WF}{\mathrm{WF}}
\newcommand{\UB}{\mathrm{UB}}
\newcommand{\Tr}{\mathrm{Tr}}
\newcommand{\G}{\mathcal G}
\newcommand{\M}{\mathcal M}
\newcommand{\ind}{\mathbf{1}}
\newcommand{\dd}{\,\mathrm d}
\title{First-Order Convergence to Local Minimax Points}
\author{Yixuan Chen\(^{\ast}\)\qquad
        Kangning Cui\(^{\dagger}\)\qquad
        Jeonseong Kim\(^{\ddagger}\)\qquad
        Wei Tang\(^{\ast}\)}
\date{}

\begin{document}
\makeatletter
\begin{center}
  {\LARGE\bfseries \@title\par}
  \vspace{0.6em}
  {\large \@author\par}
  \vspace{0.25em}
  {\small
    \(^{\ast}\)\,University of Oxford\qquad
    \(^{\dagger}\)\,City University of Hong Kong (Dongguan)\qquad
    \(^{\ddagger}\)\,Yonsei University\par}
  \vspace{0.2em}
  {\footnotesize\itshape Authors are listed alphabetically by surname.\par}
\end{center}
\makeatother
\begin{abstract}
We study the first-order convergence problem for local minimax points posed by Chae, Kim, and Kim (2023). For payoffs with locally Lipschitz gradients, we construct a deterministic gradient method that needs no Lipschitz bound. Whenever its reported sequence converges, the limit is a local minimax point, and every local minimax point is attained by starting there. A solution isolated among stationary points attracts an open neighborhood, even with a singular Hessian and no linear bound on the response radius. For every uniform Borel method, deterministic or randomized, there is a bounded \(C^\infty\) game in three variables whose unique local minimax point has a basin of measure zero, even if the method may converge to incorrect points on other runs. Under strict second-order conditions, a second method achieves local geometric convergence with \(d+2\) gradient queries and \(O(d^3)\) arithmetic operations per round.

\end{abstract}

\section{Introduction}

In a sequential zero-sum game, the minimizer chooses \(x\) before the maximizer chooses \(y\). A deviation that lowers \(f(x,y)\) with \(y\) fixed may cease to be profitable once the maximizer responds. The local minimax definition of \citet{jin} allows the response neighborhood to shrink at a different rate from the minimizer's neighborhood.

\citet{colt} asked whether a first-order method can converge only to local minimax points. Even at an isolated stationary point, a singular Hessian can hide both the scale of the required response and the terms that decide whether it succeeds. Consider
\begin{equation}\label{eq:cubic}
                 f_\pm(x,y)=-(x-y^3)^2\pm y^8.
\end{equation}
The two games satisfy
\begin{align*}
 \partial_x f_\pm&=-2(x-y^3),&
 \partial_y f_\pm&=6y^2(x-y^3)\pm8y^7,\\
 f_\pm(0,y)&=-y^6\pm y^8,& f_\pm(0,0)&=0.
\end{align*}
In each game, stationarity gives \(x=y^3\) and then \(y=0\). At the origin both Hessians equal \(\operatorname{diag}(-2,0)\), and \(y=0\) is a strict local maximizer at \(x=0\).

For \(f_+\), the feasible response \(y=\sqrt[3]{x}\) gives \(f_+(x,y)=y^8\ge0\). Thus a radius of \(\delta^{1/3}\) suffices to recover the reference payoff for every \(|x|\le\delta\). Conversely, at \(x=\delta>0\), any sufficiently small response with nonnegative payoff satisfies
\[
                  \delta\le |y|^3+|y|^4\le2|y|^3.
\]
The smallest radius that suffices uniformly over \(|x|\le\delta\) is therefore \(\Theta(\delta^{1/3})\). The origin is a local minimax point but admits no linear response bound. For \(f_-\), every sufficiently small response to \(x=\delta>0\) gives strictly negative payoff, ruling out local minimaxity. Multiplication by a smooth compactly supported cutoff equal to one near the origin gives globally Lipschitz gradients while preserving this local behavior.

Since the two games agree through second order, we test the payoff inequalities of \citet{jin} directly. Fixing the response radius first lets us search for an input neighborhood on which the maximizer can recover the reference payoff, even when the relation between the two radii is unknown.

\subsection{Results}

The difficulty in testing the payoff inequalities is that a single response radius can mask a failure at a finer scale. The method in Theorem~\ref{thm:main} searches for an input neighborhood separately at each dyadic response radius. Gradient integration lets us compare payoffs at a growing set of candidate centers. Near an isolated stationary solution the candidates coalesce, so the method attracts a neighborhood even in the degenerate, non-calm case of \(f_+\).

Theorem~\ref{thm:lower} shows what can go wrong when the solution lies on a line of stationary points. We encode two trees in a smooth game so that locating its unique solution reveals which tree has an infinite branch. Membership in the solution set is Borel measurable jointly in the tree pair and the point. Yet positive-measure success on every game would give a Borel rule for distinguishing the two cases, which a separation theorem precludes.

Our third main result, Theorem~\ref{thm:strict}, replaces the grid search by a matrix computation at strict local minimax points. A two-query gradient update contracts near every nonsingular stationary point. Signed minors of a finite-difference matrix identify which limits satisfy the strict curvature conditions, using \(d\) additional gradient queries per round.

\subsection{Related work}

\paragraph{Local optimality.}
\citet[Lemma~16]{jin} characterize local minimaxity at \((x_*,y_*)\) by local maximality in \(y\) and local minimality at \(x_*\) of the envelopes
\(x\mapsto\max_{\norm{y-y_*}\le\varepsilon}f(x,y)\)
for all sufficiently small \(\varepsilon>0\). \citet[Section~3.1]{zhang} develop this characterization and establish norm invariance. A point is \emph{calm} if perturbations of size \(\delta\) admit responses within \(O(\delta)\) \citep{ma}. \citet{colt} also propose restricting the response displacement to the range of the maximizer Hessian.

\paragraph{Gradient dynamics.}
Two-timescale gradient descent ascent (GDA) is locally stable at strict points for sufficiently large timescale separation \citep{jin,fiez}. Follow-the-Ridge tracks local responses with an inverse Hessian correction \citep{wang}. Two-timescale extragradient (EG) accommodates some singular maximizer Hessians via a restricted Schur complement \citep{eg}. Alternating updates with increasing separation extend these guarantees \citep{kim}. As \citet{colt} explain, the refined second-order conditions used to analyze EG can still hold at points that fail the payoff inequalities. On hypercubes, \citet[Theorem~9]{ridge} give a second-order method for finding min-max critical points.

\paragraph{Attraction to calm solutions.}
Given a global Hessian bound for a \(C^2\) payoff, \mbox{CA-GDA} augments gradient updates with an auxiliary variable and a one-bit comparison with an adaptive margin \citep{hu}. Two function values implement the comparison. Near any calm solution with nonsingular full Hessian, CA-GDA returns that solution or converges geometrically to it after finitely many restarts, even if the maximizer block is singular \citep[Theorem~5.1]{hu}. If all stationary points are nondegenerate and a calm solution exists, \citet[Theorem~5.2]{hu} prove almost-sure convergence of the entire sequence to a calm solution from every nonstationary start. In addition to the cost per candidate update in Table~\ref{tab:comparison}, CA-GDA queries a gradient initially and at each newly sampled center in global exploration. Each CA-GDA candidate update uses a fixed number of oracle queries. By the inverse function theorem, an invertible full Hessian implies stationary isolation, so Theorem~\ref{thm:main} extends local attraction to degenerate or non-calm solutions isolated in \(\Stat(f)\) via a growing grid search.

\begin{table}[!ht]
\centering
\caption{First-order methods for sequential games. Costs are per update, stage or round.}
\label{tab:comparison}
\footnotesize
\setcitestyle{citesep={;\newline}}
\setlength{\tabcolsep}{3pt}
\renewcommand{\arraystretch}{1.0}
\begin{tabularx}{\linewidth}{@{}>{\raggedright\arraybackslash}p{.230\linewidth}>{\raggedright\arraybackslash}p{.158\linewidth}>{\raggedright\arraybackslash}X>{\raggedright\arraybackslash}p{.244\linewidth}@{}}
\toprule
\textbf{Method} & \textbf{Target class} & \textbf{Convergence / basin guarantee} & \textbf{Oracle \& stage cost}\\
\midrule
\mbox{Two-timescale} GDA\newline \citep{jin,fiez}
& Strict points
& Local attraction for suitable steps and separation
& 1 gradient per update; tuned steps\\
\addlinespace[3pt]
\mbox{Two-timescale} EG\newline \citep{eg,kim}
& Refined second-order conditions
& Local stability under spectral and step size conditions
& 2 gradients per update (\(O(1)\) for alternating variants); \(L\)-based steps\\
\addlinespace[3pt]
CA-GDA\newline \citep{hu}
& Nondegenerate calm points
& Local geometric convergence after finitely many restarts; global a.s.\ under the stated assumptions
& 1 gradient + 1 comparison (2 values) per candidate update; known \(L\)\\
\midrule
\textbf{Theorem~\ref{thm:main}}
& All local minimax points
& Attainable limits exactly \(\LMM(f)\); local attraction iff isolated in \(\Stat(f)\) (Cor.~\ref{cor:basin})
& \((4n^2+1)^d\) gradients at stage \(n\) (Prop.~\ref{prop:reuse}); no \(L\) needed\\
\addlinespace[3pt]
\textbf{Theorem~\ref{thm:strict}}
& Strict points \(\M(f)\)
& Attainable limits exactly \(\M(f)\); local geometric convergence
& \(d+2\) gradients and \(O(d^3)\) arithmetic per round (2~iterates); known \(L\)\\
\bottomrule
\end{tabularx}
\end{table}
\FloatBarrier

\section{The convergence question}\label{sec:results}

Let \(p,q\ge1\), \(d=p+q\), and \(z=(x,y)\in\R^p\times\R^q\). In the game
\(\min_{x\in\R^p}\max_{y\in\R^q}f(x,y)\),
write \(g=\nabla f=(\nabla_x f,\nabla_y f)\) for the ordinary gradient, \(\Stat(f)=\{z:g(z)=0\}\), and \(H=Dg\) when it exists. We use the Euclidean norm \(\norm{\cdot}\) and its induced matrix norm, and write \(\supn{\cdot}\) for the maximum norm.

\begin{definition}[Local minimax point, \citealp{jin}]\label{def:lmm}
A point \(z=(x,y)\) belongs to \(\LMM(f)\) if there exist \(\delta_0>0\) and \(h:(0,\delta_0]\to[0,\infty)\) with \(h(\delta)\to0\) as \(\delta\downarrow0\) such that
\begin{equation}\label{eq:lmm}
 f(x,y+b)\le f(x,y)\le
       \max_{\norm v\le h(\delta)} f(x+a,y+v)
 \qquad(\norm a,\norm b\le\delta)
\end{equation}
for every \(0<\delta\le\delta_0\).
\end{definition}

The first inequality tests local maximality in \(y\) at fixed \(x\). The second allows the maximizer to recover \(f(x,y)\) after any perturbation of \(x\) of size at most \(\delta\). The response radius need only tend to zero. Calmness requires that some admissible \(h\) satisfy \(h(\delta)=O(\delta)\).

\paragraph{Methods and basins.}
A single program takes the dimensions and an initialization \(u\), with \(z_0(u)=u\). At each stage it may make finitely many adaptive gradient queries, including at points other than its reported iterates. We allow exact real arithmetic, rational constants, comparisons, integer loops and finite storage at each stage. If a method halts and returns a point, we repeat that output thereafter.

Convergence means convergence of the entire reported sequence in \(\R^d\). For a deterministic method, \(z\) is an attainable limit if its basin
\(\mathcal B_f(z)=\{u:z_j(u)\to z\}\)
is nonempty. It attracts a neighborhood if this basin contains an open neighborhood of \(z\).

A uniform Borel method uses the same Borel rules for queries, stopping decisions and outputs on every instance, given the initialization, finite history and any random seed. This measurability requirement covers ordinary arithmetic, comparison and sampling rules and imposes no computability requirement.

\pagebreak[3]
\begin{samepage}
\begin{theorem}[Exact limits and attraction]
A single deterministic gradient-only method satisfies the following for every \(f\in C^1(\R^d)\) with locally Lipschitz gradient. The method needs no Lipschitz bound.\label{thm:main}
\begin{enumerate}
\item \textup{\textbf{Correctness.}} For every \(u\), if \(z_j(u)\to z\in\R^d\), then \(z\in\LMM(f)\).
\item \textup{\textbf{Local attraction.}} If \(z\in\LMM(f)\) is isolated in \(\Stat(f)\), then \(\mathcal B_f(z)\) contains an open neighborhood of \(z\).
\item \textup{\textbf{Attainability.}} For every \(z\in\LMM(f)\), we have \(z_j(z)\to z\).
\end{enumerate}
In particular,
\begin{equation}\label{eq:attain}
              \{z:\mathcal B_f(z)\ne\varnothing\}=\LMM(f).
\end{equation}
\end{theorem}
\end{samepage}

Part (iii) applies even on a continuum of solutions. For attraction, the distinction between isolation in \(\Stat(f)\) and isolation in \(\LMM(f)\) matters even when the latter set is a singleton.

\begin{theorem}[A measurable obstruction to attraction]\label{thm:lower}
There is a family \(\mathcal F\) of bounded \(C^\infty\) games on \(\R^2\times\R\), with a common gradient Lipschitz bound and a unique local minimax point \(z_f\) for each \(f\in\mathcal F\), for which the following statements hold. Methods may query values and gradients and receive this bound.
\begin{enumerate}
\item For every uniform deterministic Borel method there exists \(f\in\mathcal F\) with
\[
                  \operatorname{Leb}_3(\mathcal B_f(z_f))=0.
\]
\item For every uniform randomized Borel method with seed drawn from a standard Borel probability space \((\Omega,\nu)\), there exists \(f\in\mathcal F\) with
\[
 (\operatorname{Leb}_3\otimes\nu)
       \{(u,\omega):z_j(u,\omega)\to z_f\}=0.
\]
Thus for Lebesgue-almost every start, convergence to \(z_f\) has probability zero.
\end{enumerate}
\end{theorem}

\section{Searching for a neighborhood at each scale}\label{sec:algorithm}

At each response radius \(2^{-k}\) we search for an input radius \(2^{-m_k}\), using gradient integration to test the payoff inequalities at candidate centers.

Fix an initialization \(u\) and a payoff as in Theorem~\ref{thm:main}. Write \(U_\ell(r)=[-r,r]^\ell\). On \(u+U_d(2)\) let \(L_u\) be a Euclidean Lipschitz constant for \(g\) and \(K_u\) a Lipschitz constant for \(f\) in \(\supn{\cdot}\). Both exist on this compact convex cube and enter only the analysis.

\subsection{A continuous test for fixed radii}

For \(k,m\ge1\), set \(s=2^{-k}\) and \(r=2^{-m}\). With \(\Delta_c(w)=f(c+w)-f(c)\), define the defect at \(c=(x,y)\) by
\begin{equation}\label{eq:defect}
 \Phi_{k,m}(c)=
 \max\left\{
   \max_{b\in U_q(r)}\Delta_c(0,b),\
   \max_{a\in U_p(r)}\Bigl[-\max_{v\in U_q(s)}\Delta_c(a,v)\Bigr]
 \right\}.
\end{equation}
The largest gain at fixed \(x\) is nonnegative since \(b=0\) is feasible. The largest deficit after a best response can be negative. Hence \(\Phi_{k,m}(c)=0\) exactly when both inequalities hold on these cubes. The defect is continuous in \(c\) and nonincreasing in \(m\).

\begin{lemma}\label{lem:scales}
For each \(z\in\R^d\),
\begin{equation}\label{eq:scales}
 z\in\LMM(f)\quad\Longleftrightarrow\quad
     \forall k\ge1\ \exists m\ge1\quad \Phi_{k,m}(z)=0.
\end{equation}
Every such point is stationary.
\end{lemma}
\begin{proof}
Fix \(k\) and choose a radius \(\delta\) in Definition~\ref{def:lmm} with \(h(\delta)\le2^{-k}\). For large enough \(m\), both input cubes fit inside their respective Euclidean balls of radius \(\delta\). The response ball fits inside \(U_q(2^{-k})\).

Conversely choose witnesses \(m_k\) in~\eqref{eq:scales}. Monotonicity allows us to make them strictly increasing. Set \(\delta_0=2^{-m_1}\) and define on the whole interval \((0,\delta_0]\)
\[
 h(\delta)=\sqrt q\,2^{-k}
       \quad\text{if }2^{-m_{k+1}}<\delta\le2^{-m_k},\qquad k\ge1.
\]
These disjoint intervals cover \((0,\delta_0]\), since \(m_k\to\infty\), and \(h(\delta)\to0\) as \(\delta\downarrow0\). The Euclidean input balls lie inside the tested cubes, and the response cube lies inside the ball of radius \(h(\delta)\).

Local maximality gives \(g_y(z)=0\). For a unit direction \(a\in\R^p\), choose \(v_t\to0\) such that \(f(x+ta,y+v_t)\ge f(z)\) for small \(t>0\). Since \(f(x,y+v_t)\le f(z)\),
\[
  0\le\frac{f(x+ta,y+v_t)-f(x,y+v_t)}{t}
           \longrightarrow g_x(z)\tr a .
\]
Applying the same argument to \(-a\) gives \(g_x(z)=0\).
\end{proof}

The order of the quantifiers in~\eqref{eq:scales} matters. For fixed \(k\), letting \(m\to\infty\) drives the defect to zero at any center, since the input cubes collapse and \(v=0\) is feasible. Convergence must therefore force each counter \(m_k\) to stabilize at a finite witness.

\subsection{Approximating the test with gradients}

At stage \(n\ge1\) use the grids
\(\G_n^\ell(r)=\{rj/n^2:j\in\mathbb Z^\ell,\ \supn j\le n^2\}\).
For \(c\in u+U_d(1)\) and \(\supn w\le1\), approximate each line integral by a left-endpoint Riemann sum,
\begin{equation}\label{eq:quad}
 \Delta_c(w)=\int_0^1 g(c+tw)\tr w\dd t,\qquad
 B_n(c,w)=\frac{1}{n^2}\sum_{i=0}^{n^2-1}g(c+iw/n^2)\tr w .
\end{equation}
Let \(\widehat\Phi^{\,n}_{k,m}(c)\) denote~\eqref{eq:defect} with \(\Delta_c\) replaced by \(B_n(c,\cdot)\) and each cube by its grid.

\begin{lemma}[Uniform approximation]\label{lem:approx}
Each \(\Phi_{k,m}\) is \(2K_u\)-Lipschitz on \(u+U_d(1)\) in \(\supn{\cdot}\). With \(A_u=2K_u+L_u d/2\), for all \(n,k,m\ge1\) and \(c\in u+U_d(1)\),
\begin{equation}\label{eq:error}
       |\widehat\Phi^{\,n}_{k,m}(c)-\Phi_{k,m}(c)|\le A_u/n^2.
\end{equation}

\end{lemma}
\begin{proof}
Moving the center changes each payoff difference by at most \(2K_u\) times the maximum-norm displacement. Extrema preserve this bound.

The integrand \(t\mapsto g(c+tw)\tr w\) has Lipschitz constant at most \(L_u\norm w^2\le L_u d\). Integrating the left-endpoint error on each subinterval gives
\[
                    |B_n(c,w)-\Delta_c(w)|\le L_u d/(2n^2).
\]
Every displacement can be rounded to its grid with maximum-norm error at most \(n^{-2}\). For fixed \(a\), rounding the maximizer's response \(v\) changes the inner optimum by at most \(K_u/n^2\). This optimum is itself \(K_u\)-Lipschitz in \(a\), so rounding \(a\) costs at most another \(K_u/n^2\). Rounding \(b\) costs at most \(K_u/n^2\). Taking the larger error and adding the quadrature error gives~\eqref{eq:error}.
\end{proof}

The tolerance \(1/n\) eventually absorbs \(A_u/n^2\) for every unknown constant \(A_u\).

\subsection{The multiscale algorithm}

Small gradients need not locate a flat stationary point to grid accuracy. For \(g(t)=t^3\), the test \(|g(t)|\le1/n\) admits \(|t|=n^{-1/3}\), much larger than \(n^{-2}\). Algorithm~\ref{alg:main} uses the nearest small-gradient grid point \(w_n\) to localize the search and tests a set \(C_n\) of nearby candidates to determine the gap between reports. This allows a rounded copy of the solution to pass even if \(w_n\) is too far away.

\begin{algorithm}[!ht]
\caption{Multiscale search for a local minimax point}\label{alg:main}
\begin{algorithmic}[1]
\REQUIRE Initial point \(u\in\R^d\), dimensions \(p,q\), gradient oracle \(g\)
\STATE Output \(z_0=u\). Let \(e\) be the first coordinate vector.
\FOR{\(n=1,2,\ldots\)}
\STATE Set \(m_n\gets1\), retaining \(m_1,\ldots,m_{n-1}\).
\STATE Form \(A_n\gets\{c\in u+\G_n^d(1):\supn{g(c)}\le1/n\}\).
\IF{\(A_n=\varnothing\)}
\STATE Set \(w_n\gets u\), \(D_n\gets1\), \(F_n\gets\{1,\ldots,n\}\).
\ELSE
\STATE Choose \(w_n\in\arg\min_{c\in A_n}\supn{c-u}\), breaking ties lexicographically.
\STATE Set \(r_n\gets\supn{w_n-u}\) and \(C_n\gets\{c\in A_n:\supn{c-u}\le2r_n\}\).
\STATE Set \(F_n\gets\{1\le k\le n:\min_{c\in C_n}\widehat\Phi^{\,n}_{k,m_k}(c)>1/n\}\).
\STATE Set \(D_n\gets\max(\{\diam_\infty C_n\}\cup\{2^{-k}:k\in F_n\})\).
\ENDIF
\STATE Set \(m_k\gets m_k+1\) for every \(k\in F_n\).
\STATE Output \(z_{2n-1}=w_n\) and \(z_{2n}=w_n+D_ne\).
\ENDFOR
\end{algorithmic}
\end{algorithm}

\FloatBarrier
A scale \(k\) passes when at least one center \(c\in C_n\) satisfies \(\widehat\Phi^{\,n}_{k,m_k}(c)\le 1/n\). Different scales may use different centers. Retaining \(m_k\) across stages allows the search at response scale \(k\) to resume from its current input radius, shrinking it only when the approximate test fails.

The gap \(D_n=\norm{z_{2n}-z_{2n-1}}\) controls both sources of uncertainty. Its diameter term forces all retained centers to share the limit of a convergent run. The weights \(2^{-k}\) assigned to failed scales \(k\in F_n\) allow failures at increasingly fine scales while forcing each fixed scale to pass eventually.

\subsection{Convergence of the multiscale search}

\begin{proof}[Proof of Theorem~\ref{thm:main}]
Suppose first that \(z_j\to z\). Then \(w_n\to z\) and \(D_n\to0\). Hence \(A_n\) is eventually nonempty and \(\diam_\infty C_n\to0\). As \(w_n\in C_n\), every choice \(c_n\in C_n\) tends to \(z\).

Fix \(k\). Each failure at scale \(k\) forces \(D_n\ge2^{-k}\). There are only finitely many such failures. From some stage on \(m_k\) has a fixed value \(m\), and there is a center \(c_n\in C_n\) with
\[
             0\le\Phi_{k,m}(c_n)\le 1/n+A_u/n^2
\]
by Lemma~\ref{lem:approx}. Hence \(\Phi_{k,m}(z)=0\) by continuity. Since \(k\) was arbitrary, Lemma~\ref{lem:scales} gives (i).

For part (ii), let \(z_*\in\LMM(f)\) be the only stationary point of \(z_*+U_d(R)\) for some \(0<R<1\). Take \(a_0=\supn{u-z_*}<R/4\). Since \(a_0<R/4<1\), we have \(z_*\in u+U_d(1)\). Round \(z_*\) to a nearest point \(c_n^*\) of \(u+\G_n^d(1)\). Stationarity gives
\begin{equation}\label{eq:round}
       \supn{c_n^*-z_*}\le n^{-2},\qquad
       \supn{g(c_n^*)}\le L_u\sqrt d\,n^{-2}.
\end{equation}
Thus \(c_n^*\in A_n\) eventually and \(\limsup_n r_n\le a_0\). Since \(\supn{g(w_n)}\le1/n\) eventually, every cluster point of the sequence \((w_n)\) is stationary. It lies within \(a_0\) of \(u\), hence within \(2a_0\) of \(z_*\) in the maximum norm. By compactness and isolation, \(w_n\to z_*\) and \(r_n\to a_0\).

Now take any convergent subsequence \(c_{n_k}\to c\) with \(c_{n_k}\in C_{n_k}\) and \(n_k\to\infty\). Since \(\supn{g(c_{n_k})}\le1/n_k\) and \(\supn{c_{n_k}-u}\le2r_{n_k}\), the limit is stationary and satisfies
\[
 \supn{c-z_*}\le\supn{c-u}+\supn{u-z_*}
                  \le2a_0+a_0=3a_0<R.
\]
Thus \(c=z_*\), and compactness of \(u+U_d(1)\) gives \(\diam_\infty C_n\to0\). We also have \(c_n^*\in C_n\) eventually. Indeed, if \(a_0>0\), then \(\supn{c_n^*-u}\to a_0\) whereas \(2r_n\to2a_0\). If \(a_0=0\), we have \(c_n^*=u\) and \(C_n=\{u\}\).

Fix a scale \(k\) and choose \(m\) with \(\Phi_{k,m}(z_*)=0\). For all \(m'\ge m\), monotonicity, Lemma~\ref{lem:approx} and~\eqref{eq:round} yield
\begin{equation}\label{eq:success}
 \widehat\Phi^{\,n}_{k,m'}(c_n^*)\le
 \Phi_{k,m'}(z_*)+(2K_u+A_u)/n^2=(2K_u+A_u)/n^2.
\end{equation}
The right side is eventually smaller than \(1/n\), uniformly in \(m'\). Infinitely many failures at scale \(k\) would force \(m_k\to\infty\), after which~\eqref{eq:success} precludes further failures. Thus every fixed scale eventually passes. For any \(J\), once the first \(J\) scales pass permanently, every remaining failure has weight at most \(2^{-J-1}\). The definition of the gap gives \(D_n\to0\), proving part (ii).

Finally, start at any \(u=z_*\in\LMM(f)\). Then \(g(u)=0\), so \(r_n=0\) and \(C_n=\{u\}\) for every \(n\). Estimate~\eqref{eq:success} applies with \(c_n^*=u\). The same argument gives \(D_n\to0\), proving part (iii).
\end{proof}

\begin{corollary}[Basins of the multiscale method]\label{cor:basin}
For the method above, a local minimax point attracts a neighborhood if and only if it is isolated in \(\Stat(f)\). If \(z\) is a nonisolated stationary point in \(\LMM(f)\), then
\[
              \mathcal B_f(z)\cap\{u:\supn{u-z}<1\}=\{z\}.
\]
\end{corollary}
\begin{proof}
Suppose \(z_j(u)\to z\) with \(0<a_0=\supn{u-z}<1\). Then \(w_n\to z\), \(r_n\to a_0\), and \(\diam_\infty C_n\to0\). If \(z\) is nonisolated in \(\Stat(f)\), choose another stationary point \(z'\) so close to \(z\) that \(\supn{u-z'}<\min(1,2a_0)\). Rounding \(z'\) as in~\eqref{eq:round} gives points in \(A_n\) and eventually in \(C_n\). Their limit \(z'\ne z\) contradicts the diameter bound. The other direction follows from Theorem~\ref{thm:main}.
\end{proof}

When a solution is not isolated in \(\Stat(f)\), Corollary~\ref{cor:basin} excludes every other nearby start from its basin. This restriction is specific to Algorithm~\ref{alg:main}. For \(f(x,y)=-y^2\), ordinary GDA with step size \(\eta\in(0,1)\) gives \((x_j,y_j)=(x_0,(1-2\eta)^j y_0)\to(x_0,0)\). The basin of each solution \((x_*,0)\) is therefore \(\{x_*\}\times\R\). It has empty interior but contains nonsolutions arbitrarily close to \((x_*,0)\). Section~\ref{sec:lower} asks whether a uniform method can guarantee a basin of positive measure.

\subsection{Oracle cost}\label{sec:cost}

Let \(N_n=(2n^2+1)^d\). The search for candidates uses \(N_n\) gradient queries. There are at most \(nN_n\) pairs of a scale and a candidate center. Each pair uses at most \(2N_n\) payoff differences, each costing \(n^2\) queries in~\eqref{eq:quad}. This gives a bound of \(N_n+2n^3N_n^2\) queries at stage \(n\). All grids and radii can be generated by integer loops and rational arithmetic. Each counter advances at most once per stage.

\begin{proposition}[Reusing gradient samples]\label{prop:reuse}
The conclusions of Theorem~\ref{thm:main} hold with at most \((4n^2+1)^d\) gradient queries at stage \(n\), all chosen before observing any replies from that stage.
\end{proposition}
\begin{proof}
Query the lattice \(u+n^{-2}\mathbb Z^d\) inside \(u+U_d(2)\). It contains the candidate grid. To estimate \(f(b)-f(u)\) at each lattice point \(b\), walk from \(u\) to \(b\) in coordinate order.

On each lattice edge from \(a\) to \(a+h\), use \(g(a)\tr h\) as the increment. Its error is at most \(L_u/(2n^4)\). There are at most \(2dn^2\) edges in the path, so the total error is at most \(L_u d/n^2\).

Subtract the estimate at \(c\) from that at the lattice point nearest to \(c+w\), breaking ties lexicographically. Including rounding, the error is at most \((2L_u d+K_u)/n^2\). Adding the grid error \(2K_u/n^2\) yields the analogue of~\eqref{eq:error} with \(A_u'=2L_u d+3K_u\) at every candidate grid center \(c\in u+\G_n^d(1)\). This bound and the \(2K_u\)-Lipschitz property of \(\Phi_{k,m}\) in Lemma~\ref{lem:approx} suffice for the proof of Theorem~\ref{thm:main}.
\end{proof}

Proposition~\ref{prop:reuse} counts queries at one stage. The extrema still require a grid search, and the stage at which a prescribed accuracy is reached depends on the game.

\section{A unique solution with a basin of measure zero}\label{sec:lower}

We first encode branches of two trees by real numbers. We then construct a smooth game whose local minimax points correspond exactly to these branches. If a method succeeded on a set of positive measure for every encoded game with a unique local minimax point, its success probability on the negative half-axis would distinguish two classes of trees that no Borel set can separate.

\subsection{Two trees and a smooth function}

Write \(\N=\{0,1,\ldots\}\). A tree is a prefix-closed subset of \(\N^{<\N}\), the set of finite strings of natural numbers. Let \(\Tr\) be the space of these trees with the topology of coordinatewise membership. Prefix closure is a closed condition in \(\{0,1\}^{\N^{<\N}}\), so \(\Tr\) is a Polish space and hence a standard Borel space. A branch is an infinite sequence all of whose finite prefixes belong to the tree. Let \(\WF\) be the set of trees without a branch and \(\UB\) the set of trees with exactly one branch. For a node \(s\), its depth \(|s|\) is its length. The root \(\varnothing\) has depth zero. A countably branching tree can have arbitrarily long finite paths and no infinite branch, as when the root has one finite chain of each length.

\begin{lemma}[{\citealp[Theorem~3]{ck}}]\label{lem:sep}
No Borel subset of \(\Tr^2\) contains \(\UB\times\WF\) and is disjoint from \(\WF\times\UB\).
\end{lemma}
\citet[p.~3]{camerlo} states the result in this form. Appendix~\ref{app:sep} gives a direct proof.

For a pair \(T=(T_-,T_+)\), assign root intervals \((-2,-1)\) and \((1,2)\) to the two sides. If a node has interval \((a,a+\ell)\), give its child \(j\in\N\) the interval
\begin{equation}\label{eq:interval}
              (a+2^{-j-2}\ell,\ a+3\cdot2^{-j-3}\ell).
\end{equation}
The closed child intervals are pairwise disjoint. The right endpoint offset of child \(j+1\) is smaller than the left endpoint offset of child \(j\), since \(3\cdot2^{-(j+1)-3}<2^{-j-2}\). They are contained in the open parent interval. Each has length at most \(\ell/8\). Nested closed intervals along a branch determine a single real number \(t\), interior to each interval on the branch. Conversely, if \(t\) lies in intervals of present nodes at unbounded depths, those nodes are comparable by inclusion of their intervals. Prefix closure gives a branch. Distinct branches give distinct numbers. Let \(E_T\) be the resulting set of real numbers.

To activate a node of depth \(m\) only when \(|y|>2^{-m}\), we use the smooth function
\[
 \rho(r)=\begin{cases}\exp(-1/r)& r>0,\\ 0&r\le0.\end{cases}
\]
Index all possible nodes, including their side labels, by distinct positive integers \(i(s)\). This enumeration is fixed independently of \(T\). For each node \(s\) let \((a_s,b_s)\) be its interval and \(r_s=2^{-|s|}\) its response threshold, with \(r_\varnothing=1\). Writing \(s\in T\) for membership on the corresponding side, define
\begin{equation}\label{eq:Q}
 Q_T(t,y)=\sum_{s\in T} 2^{-i(s)-4}\rho(t-a_s)\rho(b_s-t)
                 \bigl[\rho(y-r_s)-\rho(-y-r_s)\bigr].
\end{equation}

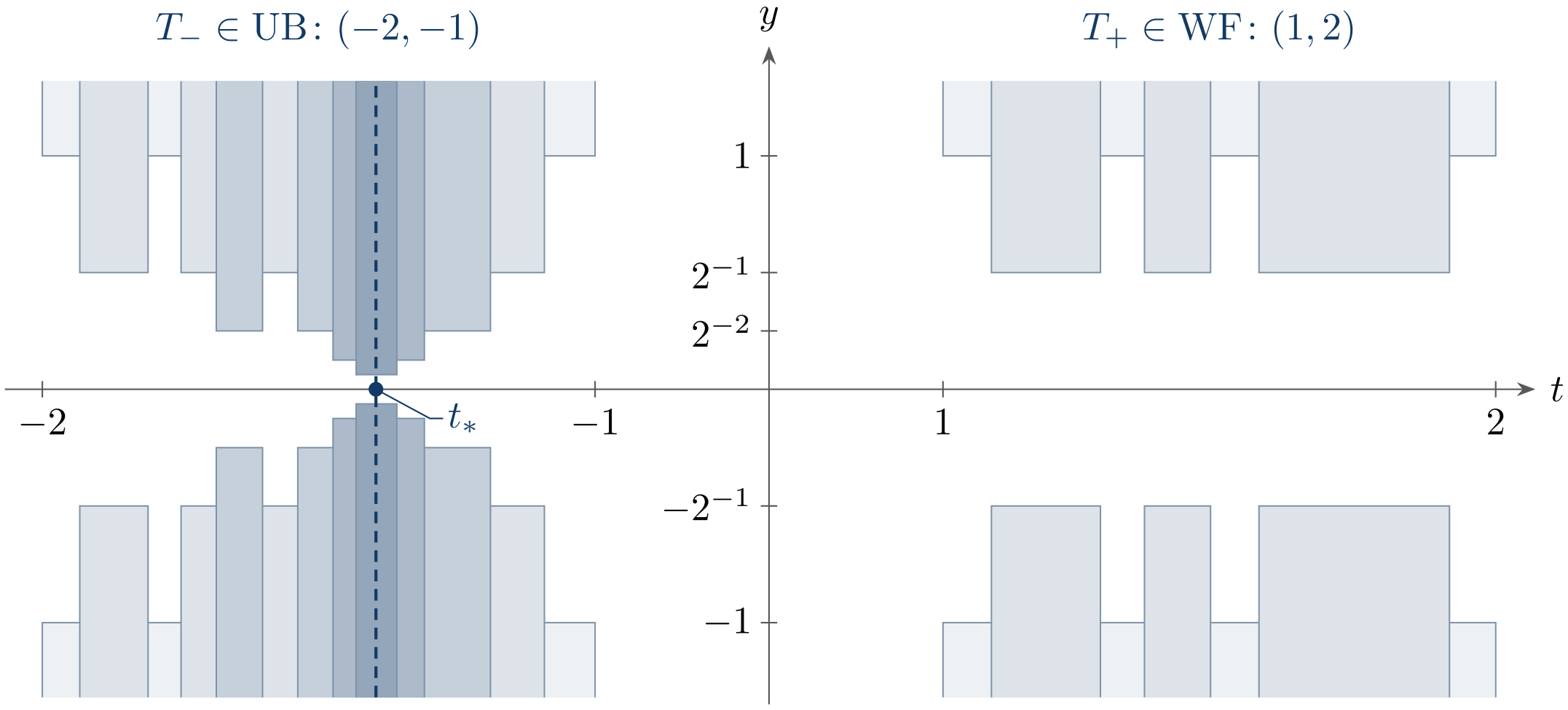
\begin{figure}[!ht]
\centering
\begin{tikzpicture}[x=1cm,y=2.12cm,>=Stealth,font=\small]
  \newcommand{\nodeband}[4]{%
    \foreach \sign in {-1,1}{
      \fill[link!#4] (#1,\sign*#3) rectangle (#2,\sign*1.32);
      \draw[link!55,line width=.38pt] (#1,\sign*1.32)--(#1,\sign*#3)
             --(#2,\sign*#3)--(#2,\sign*1.32);
    }}
  \nodeband{-6.60}{-1.58}{1}{7}
  \nodeband{1.58}{6.60}{1}{7}
  \nodeband{-6.26}{-5.64}{.5}{14}
  \nodeband{-5.34}{-2.04}{.5}{14}
  \nodeband{-5.02}{-4.60}{.25}{24}
  \nodeband{-4.28}{-2.53}{.25}{24}
  \nodeband{-3.96}{-3.13}{.125}{35}
  \nodeband{-3.75}{-3.38}{.0625}{45}
  \nodeband{2.02}{3.01}{.5}{14}
  \nodeband{3.41}{4.01}{.5}{14}
  \nodeband{4.45}{6.18}{.5}{14}
  \draw[->,black!65] (-6.94,0)--(6.96,0) node[right,text=black] {\(t\)};
  \draw[->,black!65] (0,-1.35)--(0,1.47) node[above,text=black] {\(y\)};
  \foreach \v/\lab in {1/{1},.5/{2^{-1}},.25/{2^{-2}},-.5/{-2^{-1}},-1/{-1}}{
    \draw[black!65] (-.075,\v)--(.075,\v);
    \node[left,inner sep=1.8pt] at (-.085,\v) {\(\lab\)};
  }
  \foreach \pos/\lab in {-6.60/-2,-1.58/-1,1.58/1,6.60/2}{
    \draw[black!65] (\pos,.035)--(\pos,-.035);
    \node[below] at (\pos,-.025) {\(\lab\)};
  }
  \node[text=link] at (-4.09,1.54) {\(T_-\in\UB\colon (-2,-1)\)};
  \node[text=link] at (4.09,1.54) {\(T_+\in\WF\colon (1,2)\)};
  \draw[link,densely dashed,thick] (-3.57,-1.32)--(-3.57,1.32);
  \fill[link] (-3.57,0) circle (1.9pt);
  \draw[link,thin] (-3.57,0)--(-3.08,-.125)--(-2.96,-.125);
  \node[text=link,anchor=west,inner sep=1pt] at (-2.96,-.125) {\(t_*\)};
\end{tikzpicture}
\caption{A pair in \(\UB\times\WF\). Node \(s\) is active for \(a_s<t<b_s\) and \(|y|>2^{-|s|}\). As \(|y|\) decreases to zero, only increasingly deep nodes remain active along \(t=t_*\). On the left, nesting continues toward \((t_*,0)\) beyond depth four, the last shown. The right tree ends at depth one. Enlarged horizontal spacing and widths preserve nesting and disjointness of siblings.}
\label{fig:encoding}
\end{figure}

Each node contributes only on its interval and only for \(|y|>r_s\) (Figure~\ref{fig:encoding}). The summable weights give a uniform bound at each derivative order.

\FloatBarrier

\begin{lemma}\label{lem:Q}
For each \(T\), \(Q_T\) is smooth in \((t,y)\). For each multi-index \(\alpha\) (including \(|\alpha|=0\)), the partial derivative \(\partial^\alpha Q_T\) in \((t,y)\) is uniformly bounded over \((T,t,y)\) (with a bound depending only on \(\alpha\)), jointly continuous in \((T,t,y)\), and vanishes at \(y=0\). The function is odd in \(y\), satisfies \(|Q_T|\le1/16\), and has \(\partial_y Q_T>0\) wherever \(Q_T\ne0\). For \(y>0\) it is nonnegative and nondecreasing in \(y\). For every \(t\),
\begin{align}
 t\in E_T &\quad\Longleftrightarrow\quad
       Q_T(t,\varepsilon)>0\quad\text{for every }\varepsilon>0 \label{eq:tree}\\
 &\quad\Longleftrightarrow\quad
       Q_T(t,2^{-k})>0\quad\text{for every }k\ge1. \label{eq:dyadic-tree}
\end{align}
\end{lemma}
\begin{proof}
All derivatives of \(\rho\) are bounded. The endpoints in~\eqref{eq:Q} enter by translation, so at each order the derivatives of the summands are bounded by a constant times \(2^{-i(s)-4}\), independently of interval length. Each membership indicator is continuous in \(T\), and each summand vanishes on \(|y|\le r_s\). Uniform convergence at every order gives the regularity and flatness claims.

For \(y>0\), each term is nonnegative and nondecreasing. It and its \(y\)-derivative are positive exactly when \(t\in(a_s,b_s)\) and \(y>r_s\). Oddness gives the derivative claim for \(y<0\), and the weights sum to at most \(1/16\). Positivity at every positive radius is equivalent to membership in intervals of present nodes at unbounded depths, hence to~\eqref{eq:tree}. Monotonicity gives~\eqref{eq:dyadic-tree} by taking \(2^{-k}\le\varepsilon\).
\end{proof}

\subsection{Identifying every local minimax point}

The minimizer controls two real variables \((t,u)\). The variable \(t\) specifies a possible branch and \(u\) forces the maximizer to respond. Set \(S(u)=\rho(u)-\rho(-u)\) and define
\begin{equation}\label{eq:game}
             f_T(t,u,y)=-S(u)^2+S(u)Q_T(t,y)-Q_T(t,y)^4 .
\end{equation}
The term \(-S(u)^2\) lowers the payoff as soon as the minimizer moves away from \(u=0\). A response with \(Q_T=2S\) compensates for this loss when \(u\) is small. The last term gives strict maximality in \(y\) at every branch point.

\begin{proposition}\label{prop:encoding}
The family~\eqref{eq:game} consists of bounded \(C^\infty\) functions with a common gradient Lipschitz constant, and
\[
                  \LMM(f_T)=E_T\times\{0\}\times\{0\}.
\]
All derivatives of positive order vanish along the stationary line \(\{(t,0,0):t\in\R\}\).
\end{proposition}
\begin{proof}
Since \(|S|\le1\) and \(|Q_T|\le1/16\), the payoffs are uniformly bounded. The bounded derivatives of \(S\) and Lemma~\ref{lem:Q} give a common Hessian bound and hence a common gradient Lipschitz constant. Flatness on the line follows from that of \(S\) at zero and \(Q_T\) at \(y=0\).

Abbreviate \(S=S(u)\) and \(Q=Q_T(t,y)\). The three partial derivatives are
\[
 \partial_t f_T=(S-4Q^3)Q_t,\qquad
 \partial_u f_T=S'(u)(Q-2S),\qquad
 \partial_y f_T=(S-4Q^3)Q_y.
\]
At a stationary point with \(u\ne0\), we have \(S'(u)>0\), so \(Q=2S\ne0\). Now \(Q_y>0\), giving \(S=4Q^3\). This forces \(Q^2=1/8\), contrary to \(|Q|\le1/16\). For \(u=0\), stationarity in \(y\) forces \(Q=0\). Conversely \(S=Q=0\) makes all three derivatives zero. Thus the full stationary set is
\[
               \Stat(f_T)=\{(t,u,y):u=0,\ Q_T(t,y)=0\},
\]
and the payoff at every stationary point is zero.

By Lemma~\ref{lem:scales} it suffices to examine these stationary points. Suppose first that \(y\ne0\). Keep \(t\) fixed and take \(u'\) arbitrarily close to zero with sign opposite to \(y\). Every response in the closed interval of radius \(|y|/2\) about \(y\) has the same sign as \(y\), so \(S(u')Q_T\le0\) throughout this interval. The payoff is at most \(-S(u')^2<0\). If \(y=0\) and \(t\notin E_T\), then \(Q_T(t,\cdot)\) vanishes on a fixed neighborhood of zero by~\eqref{eq:tree} and monotonicity. Again every small nonzero \(u'\) gives a strictly negative payoff there. In both cases the second inequality of~\eqref{eq:lmm} fails.

Finally, let \(t\in E_T\). At \((t,0,0)\) the first inequality holds strictly for every \(y\ne0\), since the payoff is \(-Q_T(t,y)^4\). Fix any \(\varepsilon>0\). By continuity,
\[
 Q_T(t',\varepsilon)>\tfrac12 Q_T(t,\varepsilon)>0
\]
for all \(t'\) sufficiently close to \(t\). Choose \(|u'|\) small enough that \(2|S(u')|<Q_T(t,\varepsilon)/2\) and \(|S(u')|\le1/4\). Oddness and continuity in \(y\) give a response \(|y'|\le\varepsilon\) with \(Q_T(t',y')=2S(u')\). Substitution gives
\[
              f_T(t',u',y')=S(u')^2-16S(u')^4\ge0 .
\]
These neighborhoods of \(t\) and zero work for every pair \((t',u')\) in their product. Taking \(\varepsilon=2^{-k}\) for each \(k\) proves~\eqref{eq:scales}.
\end{proof}

The construction also gives a quantitative lower bound on the response radius. A depth-\(m\) interval has length at most \(8^{-m}\), so its two spatial factors have product at most \(\exp(-4\cdot8^m)\) by \(1/a+1/b\ge4/(a+b)\) for \(a,b>0\). An active node requires \(|y|>2^{-m}\). Summing over the active nodes yields
\[
              |Q_T(t,y)|\le 2^{-4}\exp(-4/|y|^3)\qquad(y\ne0).
\]
At a branch point perturb \(u\) to \(\delta>0\). Any response giving nonnegative payoff must satisfy \(Q_T(t,y)\ge S(\delta)=\exp(-1/\delta)\). Hence \(|y|>(4\delta)^{1/3}\). Every local minimax point in this family is therefore non-calm.

\subsection{Measurability of successful convergence}

\begin{proof}[Proof of Theorem~\ref{thm:lower}]
Set
\[
  \mathcal T_-=\UB\times\WF,\qquad
  \mathcal T_+=\WF\times\UB.
\]
We call the pairs \(T\in\mathcal T_-\cup\mathcal T_+\) the \emph{promised inputs} and take
\(\mathcal F=\{f_T:T\in\mathcal T_-\cup\mathcal T_+\}\).
By Proposition~\ref{prop:encoding}, each such game has a unique local minimax point. Its first coordinate belongs to \((-2,-1)\) on \(\mathcal T_-\) and \((1,2)\) on \(\mathcal T_+\).

\paragraph{The solution relation.}
For every \(T\in\Tr^2\), Proposition~\ref{prop:encoding} and~\eqref{eq:dyadic-tree} identify \(\LMM(f_T)\) with the section at \(T\) of
\begin{equation}\label{eq:solution-relation}
 R=\bigl\{(T,z)\in\Tr^2\times\R^3:z_2=z_3=0,\quad
                    Q_T(z_1,2^{-k})>0\ \text{for all }k\ge1\bigr\}.
\end{equation}
Joint continuity makes each positivity test open. Their countable intersection is \(G_\delta\), so intersecting with the closed coordinate constraints gives a Borel relation on the whole parameter space.

\paragraph{Trajectories and limits.}
Write \(Z_j(T,a,\omega)\) for the \(j\)-th report from \(a\in\R^3\) with seed \(\omega\sim\nu\), using a singleton seed space in the deterministic case. Oracle replies are jointly continuous in \(T\) and the query point. Induction over finite histories makes each query, reply and output Borel. The event that report \(j\) is produced at a specified step is Borel, so taking the union over finite steps and assigning a fixed value elsewhere extends \(Z_j\) to a Borel map on \(\Tr^2\times\R^3\times\Omega\). We require all reports only on promised inputs. If a method halts and returns a point, that output can be repeated thereafter.

The Cauchy criterion expresses convergence by the Borel event
\[
 \mathcal C=\bigcap_{m\ge1}\ \bigcup_{N\ge1}
       \ \bigcap_{i,j\ge N}\{(T,a,\omega):\norm{Z_i-Z_j}<1/m\}.
\]
Set \(Z_\infty(T,a,\omega)=\lim_j Z_j(T,a,\omega)\) on \(\mathcal C\) and \(Z_\infty=(0,1,1)\) elsewhere. Replacing each \(Z_j\) by \((0,1,1)\) off \(\mathcal C\) gives Borel maps converging pointwise everywhere to \(Z_\infty\), so \(Z_\infty\) is Borel.

\paragraph{Separation.}
Successful convergence to a local minimax point with negative first coordinate is the event
\[
 \mathcal A_{\mathrm{good}}^-
   =\mathcal C\cap\{Z_{\infty,1}<0\}
      \cap\{(T,a,\omega):(T,Z_\infty(T,a,\omega))\in R\}.
\]
This is Borel by measurability of \((T,a,\omega)\mapsto(T,Z_\infty(T,a,\omega))\) and~\eqref{eq:solution-relation}. Standard Gaussian measure \(\gamma\) on \(\R^3\) has a strictly positive density, so \(\gamma\otimes\nu\) and \(\operatorname{Leb}_3\otimes\nu\) have the same null sets. The parameterized form of Fubini's theorem for Borel sets gives a Borel function
\[
 P_{\mathrm{good}}^-(T)
    =\int\ind_{\mathcal A_{\mathrm{good}}^-}(T,a,\omega)
                   \dd(\gamma\otimes\nu)(a,\omega).
\]
If the unique solution attracted a set of positive product measure on every promised input, then \(P_{\mathrm{good}}^->0\) on \(\mathcal T_-\). On \(\mathcal T_+\) the section of \(R\) contains no point with negative first coordinate, so \(P_{\mathrm{good}}^-=0\). The Borel set \(\{T:P_{\mathrm{good}}^-(T)>0\}\) would contradict Lemma~\ref{lem:sep}. Some promised input therefore has zero success measure, and Fubini's theorem gives the assertion for almost every initialization.
\end{proof}

The same separation argument applies to any sequence of jointly Borel reports on the full parameter space. Intersecting with the solution relation counts only runs that converge to a local minimax point, regardless of where other runs converge.

For Algorithm~\ref{alg:main}, the basin on each promised game is exactly \(\{z_f\}\). Corollary~\ref{cor:basin} excludes other starts at distance less than one in the maximum norm. More distant starts with \(\supn{u-z_f}>1\) cannot reach \(z_f\) since \(w_n\in u+U_3(1)\). At distance one, convergence would imply \(2r_n\to2>1\), hence \(C_n=A_n\) eventually. Since \(|u_2|,|u_3|\le1\), the cube contains a positive-length segment of the stationary line, \([u_1-1,u_1+1]\times\{0\}\times\{0\}\). Rounding a second point on this segment contradicts \(\diam_\infty C_n\to0\).

\section{A geometric method for strict local minimax points}\label{sec:strict}

In this section \(f\in C^2(\R^d)\). At a stationary point \(z\), write the Hessian as
\[
 H(z)=\begin{pmatrix}A&C\\C\tr&B\end{pmatrix}.
\]
Let \(\M(f)\) consist of the stationary points satisfying the strict second-order sufficient conditions
\begin{equation}\label{eq:schur}
                   B\prec0,\qquad S=A-CB^{-1}C\tr\succ0 .
\end{equation}
We use ``strict local minimax'' for this curvature-defined class, which is more specific than requiring strict local payoff inequalities. These conditions give an explicit response. Set \(R=-B^{-1}C\tr\). At \(z=(x,y)\), Taylor expansion and \(BR=-C\tr\) yield
\begin{align*}
   f(x,y+b)-f(z)&=\tfrac12 b\tr B b+o(\norm b^2),\\
   f(x+a,y+Ra)-f(z)&=\tfrac12 a\tr S a+o(\norm a^2).
\end{align*}
The signs in~\eqref{eq:schur} give Definition~\ref{def:lmm} with \(h(\delta)=\norm R\delta\). Moreover \(\det H(z)=\det B\det S\ne0\), so the inverse function theorem makes \(z\) isolated in \(\Stat(f)\). Thus Theorem~\ref{thm:main} already gives an open basin at every strict point. The curvature inequalities in~\eqref{eq:schur} allow us to replace the grid search by a matrix computation.

\pagebreak[3]
\begin{samepage}
\begin{theorem}[Local geometric convergence]
Let \(f\in C^2(\R^d)\) have globally Lipschitz gradient with known bound \(L>0\).\label{thm:strict} There is a deterministic gradient method whose attainable limits are exactly \(\M(f)\). Every \(z_*\in\M(f)\) attracts an open neighborhood. For each
\[
          1-\sigma_{\min}(H(z_*))^2/L^2<\rho<1
\]
and all sufficiently close starts, the iterates satisfy \(\norm{z_j-z_*}=O(\rho^{\lfloor j/2\rfloor})\). Each round produces two iterates using \(d+2\) gradient queries, \(O(d^3)\) arithmetic operations and \(O(d^2)\) working memory.
\end{theorem}
\end{samepage}

The method combines a two-query contraction map with a finite-difference curvature test. The map contracts near every nonsingular stationary point. The test determines which of these points can be limits of the reported sequence.

\subsection{A continuous test for strictness}

Let \(V=[v_1\ \cdots\ v_d]\) list the coordinate vectors in the order \(y_1,\ldots,y_q,x_1,\ldots,x_p\). Write \(M_{[j]}\) for the leading \(j\times j\) block of a matrix \(M\). Set
\[
 D_j(M)=(-1)^{\min(j,q)}\det M_{[j]},\qquad
 \mu(M)=\min\{1,D_1(M),\ldots,D_d(M)\}.
\]
For the reordered Hessian \(K=V\tr H(z)V\), the first \(q\) signed minors are the leading minors of \(-B\). Positivity of these minors is equivalent to \(B\prec0\) by Sylvester's criterion. Under that condition, block elimination gives
\[
               D_{q+i}(K)=\det(-B)\det S_{[i]},
                  \qquad 1\le i\le p .
\]
Only the first \(i\) rows of \(C\) enter this block elimination. Sylvester's criterion for \(S\) then gives
\begin{equation}\label{eq:margin}
      z\in\M(f)\quad\Longleftrightarrow\quad
        g(z)=0\ \text{ and }\ \mu(V\tr H(z)V)>0 .
\end{equation}
As a minimum of polynomials, \(\mu\) is continuous on all real matrices, including the generally nonsymmetric finite differences below. The test remains valid in the limit because these matrices converge to the symmetric reordered Hessian whenever the centers converge.

\subsection{Iteration and proof}

The candidate update is
\begin{equation}\label{eq:map}
 w_{n+1}=T(w_n),\qquad T(w)=w-L^{-2}\bigl(g(w+g(w))-g(w)\bigr).
\end{equation}
At \(w_n\), approximate the reordered Hessian by forward differences with step \(h_n=1/(n+1)\),
\[
 M_{n,ij}=v_i\tr\frac{g(w_n+h_nv_j)-g(w_n)}{h_n}.
\]
Round \(n\) passes if the margin \(s_n=\mu(M_n)\) satisfies \(s_n\ge\tau_n\). Starting at \(\tau_0=1\), we adapt to an unknown positive margin by setting
\begin{equation}\label{eq:threshold}
 \tau_{n+1}=\begin{cases}
 s_n/2 & 0<s_n<\tau_n,\\
 \tau_n & \text{otherwise}.
 \end{cases}
\end{equation}

\begin{algorithm}[!ht]
\caption{Gradient contraction with a curvature test}\label{alg:strict}
\begin{algorithmic}[1]
\REQUIRE Initial point \(u\), dimensions \(p,q\), gradient oracle \(g\), bound \(L>0\)
\STATE Set \(w_0\gets u\), \(\tau_0\gets1\). Let \(e\) be the first coordinate unit vector.
\STATE List the \(d=p+q\) coordinate vectors \(v_j\) in order \(y_1,\ldots,y_q,x_1,\ldots,x_p\).
\FOR{\(n=0,1,\ldots\)}
\STATE Set \(h_n\gets1/(n+1)\), \(a\gets g(w_n)\), \(b\gets g(w_n+a)\).
\STATE Query \(c_j\gets g(w_n+h_nv_j)\) for \(j=1,\ldots,d\).
\STATE Set \(U_{ij}\gets v_i\tr(c_j-a)/h_n\) for all \(i,j\), \(P\gets1\), \(s\gets1\).
\FOR{\(j=1,\ldots,d\)}
\STATE Set \(\pi\gets U_{jj}\) and \(\widehat\pi\gets-\pi\) if \(j\le q\), else \(\widehat\pi\gets\pi\).
\STATE If \(\widehat\pi\le0\), set \(s\gets0\) and break the inner loop.
\STATE Set \(P\gets P\widehat\pi\), \(s\gets\min(s,P)\).
\STATE For all \(i,\ell>j\), set \(U_{i\ell}\gets U_{i\ell}-U_{ij}U_{j\ell}/\pi\).
\ENDFOR
\STATE Report \(z_{2n}=w_n\).
\STATE Report \(z_{2n+1}=w_n+a\) if \(s\ge\tau_n\), and \(w_n+e\) otherwise.
\STATE Set \(\tau_{n+1}\gets s/2\) if \(0<s<\tau_n\), and \(\tau_{n+1}\gets\tau_n\) otherwise.
\STATE Set \(w_{n+1}\gets w_n-L^{-2}(b-a)\).
\ENDFOR
\end{algorithmic}
\end{algorithm}
\FloatBarrier

Algorithm~\ref{alg:strict} uses elimination without pivoting and computes \(s=\max\{s_n,0\}\). Since \(\tau_n>0\), replacing a nonpositive margin by zero leaves both the acceptance decision and the threshold update~\eqref{eq:threshold} unchanged.

\begin{proof}[Proof of Theorem~\ref{thm:strict}]
If \(w_n\to z\), the integral identity
\[
 \frac{g(w_n+h_nv_j)-g(w_n)}{h_n}
         =\int_0^1 H(w_n+t h_nv_j)v_j\dd t
\]
and continuity of \(H\) give \(M_n\to V\tr H(z)V\). Hence \(s_n\to s_*=\mu(V\tr H(z)V)\).

Starting from \(\tau_0=1\), rule~\eqref{eq:threshold} only changes the threshold to a positive \(s_n/2\), so \(\tau_n>0\) by induction. We have eventual acceptance if and only if \(s_*>0\). Indeed, eventual acceptance fixes the threshold at a positive lower bound for all late \(s_n\). Conversely, if \(s_*>0\), eventually \(3s_*/4<s_n<5s_*/4\). The first subsequent failure, if any, lowers the threshold below \(5s_*/8\), ensuring acceptance thereafter.

Suppose \(z_j\to z\). Then \(w_n\to z\), and only finitely many unit displacements can occur. Eventually \(z_{2n+1}-z_{2n}=g(w_n)\), so \(g(z)=0\). The threshold argument gives \(s_*>0\). Conversely, if \(w_n\to z\in\M(f)\), that argument and~\eqref{eq:margin} give eventual acceptance and \(z_{2n+1}\to z\). We have shown
\[
             z_j\to z\quad\Longleftrightarrow\quad
                   w_n\to z\ \text{ and }\ z\in\M(f).
\]

For local contraction, let \(z_*\) be any stationary point with nonsingular \(H_*=H(z_*)\). Since \(g(z_*)=0\), the map in~\eqref{eq:map} fixes \(z_*\) and
\[
     DT(z_*)=I-L^{-2}\bigl(H_*(I+H_*)-H_*\bigr)=I-L^{-2}H_*^2 .
\]
Since \(H_*\) is symmetric and nonsingular with \(\norm{H_*}\le L\), we have
\[
               \norm{DT(z_*)}=1-\sigma_{\min}(H_*)^2/L^2<1 .
\]
\begin{samepage}
Fix \(\rho\) in the range of Theorem~\ref{thm:strict}. Continuity of \(DT\) gives a ball about \(z_*\) with \(\norm{DT(w)}\le\rho\). Hence \(T\) is a contraction there and \(\norm{T(w)-z_*}\le\rho\norm{w-z_*}\). The ball is invariant under \(T\), so induction yields
\[
       \norm{w_n-z_*}\le\rho^n\norm{u-z_*}.
\]
If \(z_*\in\M(f)\), the threshold argument gives only finitely many failures, after which the odd iterates have error at most \((1+L)\rho^n\norm{u-z_*}\). This proves local geometric convergence. Starting at \(u=z_*\) also proves attainability of every point in \(\M(f)\).\par
\end{samepage}

Provided all preceding pivots are nonzero, the pivot product through step \(j\) equals the leading determinant of order \(j\). Reversing the first \(q\) signs gives the running product \(D_j(M_n)\). If a signed pivot is nonpositive, all earlier signed pivots were positive, so \(s_n\le D_j(M_n)\le0<\tau_n\). The round fails with unchanged threshold, and elimination can stop before division. Otherwise the minimum of \(1\) and the running products is \(s_n\). The \(d+2\) gradient queries supply the update and all columns of \(M_n\). Elimination uses \(O(d^3)\) arithmetic operations and \(O(d^2)\) storage.
\end{proof}

\section{Discussion}

Stationary isolation makes localization possible before any payoff comparison. In a compact neighborhood with just one stationary point, every sequence along which the gradient vanishes must approach that point. Uniqueness of a solution allows an entire line of stationary points. Even for bounded \(C^\infty\) games in three variables, no uniform Borel method can guarantee that the unique solution attracts a set of positive measure.

The grid search incurs two costs. It must locate a possibly flat stationary point and test the payoff inequalities at unknown response scales. A local error bound \(\norm{z-z_*}\le C\norm{g(z)}^\alpha\) confines candidates with \(\norm{g(z)}\le\varepsilon\) to a ball of radius \(C\varepsilon^\alpha\) near \(z_*\). The exponent alone cannot decide whether a response exists. Both games in~\eqref{eq:cubic} admit the same exponent \(1/7\), since \(8|y|^7=|g_y+3y^2g_x|\) and \(x=y^3-g_x/2\). Yet only \(f_+\) admits a payoff-restoring response. The error bound localizes the candidates without determining the response scale.

The games in~\eqref{eq:game} are infinitely flat on the stationary line and require response radii \(\Omega(\delta^{1/3})\) at every solution. At a candidate point \(z_*\), the local restricted minimax definition of \citet[Section~2.2.1]{colt} allows only displacements in \(\operatorname{range}(\nabla^2_{yy}f(z_*))\). At every stationary point \(S=Q=0\), so
\[
 \partial_{yy}f_T=(S-4Q^3)Q_{yy}-12Q^2Q_y^2=0.
\]
At a branch point the only restricted response is \(y'=0\), and \(f_T(t',u',0)=-S(u')^2<0\) for \(u'\ne0\). The branch points are therefore neither calm nor local restricted minimax points. The tree construction does not directly extend the obstruction in Theorem~\ref{thm:lower} to either class.

\clearpage
\appendix
\section{A direct proof of the tree separation lemma}\label{app:sep}

We prove Lemma~\ref{lem:sep} by encoding the evaluation of a Borel set as a branch.

\begin{proof}
Put \(X=\N^\N\) and fix enumerations of finite strings and basic cylinders in \(X\). Regard \(c\in X\) as a labeling of all finite strings. If \(t\) is the \(\ell\)-th string in the fixed enumeration, write \(c(t)=c_\ell\) for its label. The root is reachable. At a reachable node, label \(0\) means complement of child \(0\), label \(1\) means union over all children, and label \(j+2\) denotes the \(j\)-th basic cylinder with no children. In each case exactly the indicated children are reachable. Call the code valid when its reachable tree is well-founded. Write \(B_c\subseteq X\) for the Borel set encoded by a valid \(c\). Every Borel set has a valid code, since the represented sets include basic cylinders and are closed under complement and countable union.

For a valid code \(c\), evaluate its set at the point \(c\) itself. At each node record a truth bit and a natural number. Use zeros for unreachable nodes. A leaf records membership of \(c\) in the indicated cylinder. A complement negates the bit of child \(0\). A true union records the least index of a true child, and a false union requires all children to be false. At every node other than a true union the auxiliary number is zero. Well-founded recursion determines the bits uniquely. Choosing the least true child removes any ambiguity in the auxiliary numbers, even if several children are true.

Encode the assignment by \(b\in X\) using a fixed bijection between \(\{0,1\}\times\N\) and \(\N\). For \(i\in\{0,1\}\), let \(F_i\) consist of all pairs \((c,b)\) satisfying the local rules with root bit \(i\), allowing arbitrary codes \(c\). Each \(F_i\) is closed. Reachability of a node depends on finitely many ancestor labels. A violation at a false union has a true child as a witness. At a true union one need only check the recorded child and its finitely many predecessors. Each remaining rule also has violations detectable in finitely many coordinates.

Write \([s]\) for the cylinder of sequences extending \(s\). Let \(T_i(c)\) consist of those strings \(s\) of length \(n\) for which
\[
                  ([c|_n]\times[s])\cap F_i\ne\varnothing .
\]
The map \(c\mapsto T_i(c)\) is continuous since membership of \(s\) depends only on \(c|_n\). A sequence \(b\) is a branch precisely when every cylinder \([c|_n]\times[b|_n]\) meets \(F_i\). These cylinders form a neighborhood basis at \((c,b)\), so closedness makes this equivalent to \((c,b)\in F_i\). For a valid code precisely one tree has one branch and the other has none.

Suppose a Borel set \(D\) contained \(\UB\times\WF\) and avoided \(\WF\times\UB\). Then
\[
                  B=\{c:(T_0(c),T_1(c))\in D\}
\]
would be Borel. For every valid code \(c\), uniqueness of the evaluation gives
\begin{align*}
 c\notin B_c
 &\ \Longrightarrow\ (T_0(c),T_1(c))\in\UB\times\WF\subseteq D
       \ \Longrightarrow\ c\in B,\\
 c\in B_c
 &\ \Longrightarrow\ (T_0(c),T_1(c))\in\WF\times\UB
       \ \Longrightarrow\ c\notin B.
\end{align*}
Take a valid code \(c_B\) for the Borel set \(B\), so that \(B_{c_B}=B\). The two implications yield \(c_B\in B\) if and only if \(c_B\notin B\), a contradiction.
\end{proof}

\end{document}